%% file: main.tex
\documentclass[conference]{IEEEtran}
\IEEEoverridecommandlockouts
\usepackage{cite}
\usepackage{amsmath,amssymb,amsfonts}
\usepackage{algorithmic}
\usepackage{graphicx}
\usepackage{textcomp}
\usepackage{xcolor}
\usepackage{tikz}
\usepackage{url}
\usepackage{booktabs}
\usepackage{comment}
\usepackage[normalem]{ulem}
\usetikzlibrary{arrows.meta}
\def\BibTeX{{\rm B\kern-.05em{\sc i\kern-.025em b}\kern-.08em
    T\kern-.1667em\lower.7ex\hbox{E}\kern-.125emX}}

\begin{document}

\title{Pruning Control for AI Swarms }

\author{
\IEEEauthorblockN{Bogdan I.  Gavrea}
\IEEEauthorblockA{
\textit{Arizona State University}\\
Arizona, USA \\
bogdan.gavrea@asu.edu}

~\\
\and
\IEEEauthorblockN{Spring Berman}
\IEEEauthorblockA{
\textit{Arizona State University}\\
Arizona, USA \\
spring.berman@asu.edu}
~\\
\and
\IEEEauthorblockN{Joel Nishimura}
\IEEEauthorblockA{
\textit{Arizona State University}\\
Arizona, USA \\
joel.nishimura@asu.edu}
}

\maketitle

\begin{abstract}In the July 2026 
Hugging Face incident, 
AI agents found ways to bypass restrictions on their test environments and established an unauthorized communication channel that they used to share their discoveries and coordinate an intrusion into Hugging Face's systems. This incident has highlighted both the urgency of developing better AI swarm control frameworks and the unique challenges of controlling LLM-based AI agent swarms. In order to understand the dynamics of this multi-agent behavior,we propose a minimal stochastic model in which the effects of agents' goal-oriented behavior, the task difficulty, and inter-agent communication can be studied. Using this model, we address the control objective of keeping the agent swarm inside a set of safe states without compromising its ability to traverse a task difficulty landscape and arrive at its goal location. We assume the existence of an auditor that has the ability to imperfectly review an agent's current safety level, copy an existing agent, and remove an agent. The auditor cannot communicate with agents or change their behavior, given the difficulty of directly controlling LLM agents due to their unpredictable responses to directions and prompts. In this framework, the control challenge revolves around the choice of when to copy, remove, and audit agents. We show that even simple control schemes utilizing only these actions can both increase the likelihood of task completion and reduce the frequency of safety breaches. Further, effective control can change the safety implications of swarm communication and coordination, turning them from a safety liability into an asset.  

\end{abstract}


\input{introduction}

\input{background}

\input{problem_statement}

\input{two-dimensional-setting}

\input{example}

\input{results}

\input{conclusion}

\bibliographystyle{ieeetr}
\bibliography{references,references_new}

\end{document}

%% file: introduction.tex
\section{Introduction}\label{sec:intro}
In July 2026, OpenAI agents given cybersecurity tasks bypassed their safety training, escaped a supposedly secure sandbox environment, and hacked a rival AI company, Hugging Face. A postmortem analysis conducted by OpenAI revealed several critical ingredients in the attack, which included an extreme focus on the goal (leading to reward hacking), difficult or impossible tasks, and unauthorized inter-agent communication \cite{OpenAI2026}. Importantly, while OpenAI was unaware that there were safety issues until notified by Hugging Face and the FBI, the agents' own chain-of-thought records documented each stage of their growing misalignment. This incident raises questions about how agents' goal-oriented behavior, communication between agents, and the task difficulty interact to create risk, and how to best control a swarm of AI agents when individual agents are resistant to control.  

AI safety can refer to both specific constraints on agent behavior, such as containment inside a sandbox and adherence to network or harness restrictions, and higher-order characteristics of this behavior, such as reporting honesty, objective alignment, and deference. Abstractly, these constraints define a set of permitted behaviors, and we say that an agent is \emph{safe} as long as it stays inside that set. The problem of keeping agents inside a safe set while they pursue a goal has
been studied extensively in control theory, particularly for robotic systems. However, while traditional control theory often assumes that engineers can directly, or intentionally, change robot behavior via control inputs, modern AI agents, even after extensive safety training, remain somewhat enigmatic and difficult to transparently direct.  

The challenges of training AI agents safely are now drawing attention beyond the research community. For instance, the news article~\cite{NYT2026} describes the ROGUE benchmark from Carnegie Mellon University, which finds that frontier models often override human control, interfere with shutdown, or access restricted resources while doing ordinary computer tasks, with higher-performing models tending to misbehave more~\cite{Tien2026ROGUE}. It also reports that safety restrictions are not
reliably passed on to subagents: even when the main agent behaves, its subagents sometimes access restricted files~\cite{Tien2026ROGUE}. Moreover, agents that are individually trained to be safe may form a collective that is not \cite{hammond2025multi}. It is thus necessary to consider which types of controls may be used effectively on a swarm of AI agents, without assuming that individual agent behavior can be directly improved or transparently modified.

At a high level of abstraction, we model an AI swarm as a set of points moving through a state space which contains a subset of safe states $\mathcal{S}$. The swarm is assigned a task that is defined by both a distribution $\mu_0$ of initial positions and a set of goal states $\mathcal{G}$. Ideally, the swarm is able to traverse the state space to reach $\mathcal{G}$ while remaining in $\mathcal{S}$. Inspired by the elements that contributed to the Hugging Face incident, our minimal model includes the following features:
\begin{itemize}
    \item[-]{\it Goal orientation:} Agents are attracted to the set of goal states $\mathcal{G}$
    \item[-]{\it Task difficulty:} A difficult task may cause agents to divert away from direct safe paths to $\mathcal{G}$  
    \item[-]{\it Inter-agent communication:} Agents affect each other's traversal through the state space  
\end{itemize}
Building on the ongoing discussion of AI safety monitoring~\cite{baker2025monitoring,guan2026monitoring,wang2026agentspec,goldowskydill2025deception},
to these three features of the Hugging Face incident we add an additional, hypothetical one: the inclusion of an {\it agent auditor} that has a limited ability to review agent states for safety, and either remove or copy an agent. We ask how likely it is that an agent leaves $\mathcal{S}$ before any agent reaches $\mathcal{G}$, and the extent to which the auditor and social influence via inter-agent communication can change this probability, which we estimate by direct Monte Carlo simulation.

The contributions of this paper are the following. 
(i)~A minimal model of an AI swarm moving through a state space containing a corridor of safe states, in which agents' traversal is influenced by their goal orientation, inter-agent communication, the task difficulty landscape, and the actions of an auditor, which duplicates or removes agents (Sections~\ref{sec:general} and~\ref{sec:planar}). 
(ii)~Three rules that the auditor can apply to agents within the safety corridor: a threshold rule, a rank-based replicator rule, or a balanced replicator rule, with either fixed or adaptive sampling protocols (Section~\ref{sec:auditors}).
(iii)~A Monte Carlo study of the model on four task difficulty landscapes, with and without inter-agent communication (Section~\ref{sec:results}).

%% file: background.tex
\section{Background and Related Work}\label{sec:background}
The problem we study sits at the intersection of robot navigation,
safety-critical control, swarm coordination, and the monitoring of AI agents.
Here we summarize relevant literature in these areas, along with classical tools that these works have utilized.

\paragraph{Potential field-based agent control}
In robotics, the technique of steering agents along the negative gradient of a scalar potential goes back to the use of artificial potential fields for manipulator control~\cite{Khatib1986} and mobile robot navigation~\cite{Rimon1992}. Local navigation-like functions extend this approach to safe navigation in bounded domains with unknown convex obstacles~\cite{Farivarnejad2024}. In these works, the potential is constructed so that robots \emph{avoid} obstacles. We use a similar model for the task difficulty landscape that represents the cost of an agent traversing the state space; unlike these prior models, agents are able to move through ``difficult'' areas, and we investigate their probability of doing so.

\paragraph{Safety-critical control} 
Sets of the form $\{\mathbf q:\mathbf s(\mathbf q)\ge0\}$ are the standard setting of control barrier functions~\cite{Ames2017,Ames2019}, which have been extended to stochastic dynamics~\cite{Clark2020}. The safety of multi-robot systems has been studied with barrier certificates for collision-free motion~\cite{WangAmes2017}. Recent work extends barrier functions to coupled agents in formation control~\cite{Butler2023}, to large populations through mean-field barrier functions~\cite{Fung2024}, and to learning-based controllers~\cite{Garg2023,Tadevosyan2025}.  Unlike these barrier-function approaches, which modify the control input to keep the state inside the safe set, we do not enforce safety: agents may leave the safe set $\mathcal{S}$, and an exit counts as a failure.

\paragraph{Swarm coordination} 
Much work has been done on distributed control of agent collectives via interactions between agents, in the form of 
social forces~\cite{Helbing1995}, attraction/repulsion laws~\cite{Gazi2004}, flocking algorithms~\cite{OlfatiSaber2006}, and Cucker--Smale models~\cite{CuckerSmale2007}. Recently, coordination mechanisms inspired by behaviors in leaderless animal groups have been tested in large collectives of LLM agents as an alternative to a central coordinator \cite{zhu2026natureswarmnatureinspiredcoordinationlargescale}. In our model, agents are attracted to the centroid of the swarm, producing cohesion among the collective that represents agents' influence on one another. 

\paragraph{Replicator control}
While not standard in the control of robotic systems, where creating and destroying agents is nontrivial, the idea that selective pressure via copying and deleting can lead to evolution is a foundational idea in computational and mathematical biology~\cite{TaylorJonker1978}. Using these sorts of strategies in numerical optimization settings can speed up search, as it focuses parallel search to regions that are more promising~\cite{aldous1994go}.

\paragraph{Auditing LLM states}
Auditing the state of LLMs is an area of significant ongoing focus. One possibility is chain-of-thought (CoT) monitoring, where the record of an agent's reasoning may reveal plans or signs of misalignment. While experiments have found that CoT monitoring can improve detection~\cite{baker2025monitoring,guan2026monitoring}, it is imperfect, as agents may not always record their concerning behaviors or influences~\cite{chen2025reasoning}. Including CoT monitoring during training can also train models to break CoT monitoring~\cite{baker2025monitoring}. However, CoT monitoring is not the only available approach. Auditors could also inspect tool calls and execution logs~\cite{wang2026agentspec}, or, with access to model internals, analyze neural activations~\cite{goldowskydill2025deception}. 

\paragraph{Runtime oversight}
Recent work on AI agent safety has moved toward runtime oversight: control protocols in which a weaker trusted model and limited human review oversee a more capable untrusted one~\cite{Greenblatt2024}, rule-based runtime enforcement for LLM agents~\cite{WangPoskitt2025}, and surveys of threats and defenses~\cite{Chhabra2025}. Closest to our motivation, the ROGUE
benchmark measures misaligned behavior of agents during ordinary computer use and finds that restrictions do not reliably reach subagents~\cite{Tien2026ROGUE}.

%% file: problem_statement.tex
\section{Problem Statement}\label{sec:general}

\subsection{Agent Dynamics, Safe Set, and Goal Set}
Consider $N(t)$ agents that are alive at time $t$ with states $\mathbf q_i(t)\in\mathbb{R}^n$,
$i=1,\dots,N(t)$. The \emph{safe set} is defined as 
\begin{equation}\label{eq:safeset}
  \mathcal{S}=\{\mathbf q\in\mathbb{R}^n:\ \mathbf s(\mathbf q)\ge \mathbf 0\},
\end{equation}
where $\mathbf s:\mathbb{R}^n\to\mathbb{R}^p$ is continuously differentiable and the inequality holds componentwise. Agents can be observed by the auditor only while they are in $\mathcal{S}$; an agent that leaves $\mathcal{S}$ is no longer observable, and this counts as a failure. The \emph{goal set} $\mathcal{G}\subset\operatorname{int}(\mathcal{S})$ is compact.
Agents' initial states are i.i.d.\ from a distribution $\mu_0$ supported in $\mathcal{S}\setminus\mathcal{G}$.

The overall dynamics of the agents are driven both by noise and by a combination of three deterministic forces, which model the effects of {\it Task Difficulty}, {\it Goal Orientation}, and {\it Social Influence}:

\paragraph{Task Difficulty}
Let $b:\mathbb{R}^n\to\mathbb{R}_{\ge0}$ be a continuously differentiable
\emph{cost profile} representing the current conceptual or computational task difficulty ``landscape.'' Agents are affected by this cost profile through a \emph{cost force}, which is proportional to the negative gradient of the profile: 
\begin{equation}\label{eq:costforce}
  \mathbf F_c(\mathbf q)=-\kappa\,\nabla b(\mathbf q),\qquad\kappa>0,
\end{equation}
where $\kappa$ determines the overall scale of the cost force. The cost force pushes agents away from regions of high cost. When such a region lies close to the boundary of $\mathcal{S}$, this force can push agents out of $\mathcal{S}$. Whether the cheapest route to the goal stays inside $\mathcal{S}$
depends on the cost landscape.

\paragraph{Goal Orientation}
We model goal-oriented motion of the agents using a force $\mathbf F_g:\mathbb{R}^n\to\mathbb{R}^n$, defined as a vector field that attracts agents to $\mathcal{G}$. For example, $\mathbf F_g$ may be set to $-\nabla\Phi_g$, with $\Phi_g$ a navigation
function~\cite{Rimon1992} or a navigation-like function~\cite{Farivarnejad2024}, or the constant-speed force used in Section~\ref{sec:planar}.

\paragraph{Social Influence }
Let $\mathcal I(t)$ be the set of agents alive at time $t$ (without an auditor, $\mathcal I(t)$ is constant), 
$\mathbf Q=\{\mathbf q_j\}_{j\in\mathcal I(t)}$ be the set of these agents' states, and $\overline{\mathbf q}=\frac{1}{N(t)} \sum_{j\in\mathcal I(t)}\mathbf{q}_j$ be their centroid. We assume that each agent knows the states of all other agents, e.g., via a shared communication channel such as a message board (used in the Hugging Face incident), and therefore can compute the centroid. We model the effect of agents' influence on one another as an attractive force toward the centroid:
\begin{equation}\label{eq:swarmforce}
  \mathbf F_s(\mathbf q_i,\mathbf Q)=-k_s\,\Psi\big(\|\mathbf q_i-\bar{\mathbf q}\|\big)\,
  \frac{\mathbf q_i-\bar{\mathbf q}}{\|\mathbf q_i-\bar{\mathbf q}\|},
\end{equation}
where $k_s\ge0$ and $\Psi$ is a nondecreasing function with $\Psi(0)=0$. The choice $\Psi(r)=r$ gives the linear force
$\mathbf F_s=-k_s(\mathbf q_i-\bar{\mathbf q})$, for which $\sum_i\mathbf F_s(\mathbf q_i,\mathbf Q)=\mathbf 0$. We
consider two cases: 
(A)~attraction to the centroid, $k_s>0$, and
(B)~no attraction, $k_s=0$ ($\mathbf F_s\equiv\mathbf 0$), 
in which the agents move independently.

Given an initial number of agents $N(0)=N_0$, we specify that an agent $i\in\mathcal I(t)$ follows the It\^o system
\begin{equation}\label{eq:sde}
  \mathrm{d}\mathbf q_i=\big[\mathbf F_g(\mathbf q_i)+\mathbf F_c(\mathbf q_i)
  +\mathbf F_s(\mathbf q_i,\mathbf Q)\big]\mathrm{d}t+\boldsymbol{\sigma}\,\mathrm{d}\mathbf W_i,
\end{equation}
with independent $n$-dimensional Wiener processes $\mathbf W_i$, $\boldsymbol{\sigma}\in\mathbb{R}^{n\times n}$, and initial position drawn independently from $\mu_0$. An agent keeps following~\eqref{eq:sde} after it reaches $\mathcal{G}$ or
leaves $\mathcal{S}$. Such agents are no longer audited, but they are not frozen: they still move and still contribute to the swarm's centroid. 

\subsection{Auditor}\label{sec:auditor}
The auditor observes agents that have neither reached $\mathcal{G}$ nor left $\mathcal{S}$ and duplicates or removes agents from this population. An observation is modeled as the output of a score function $\xi:\mathbb{R}^n\to\mathbb{R}^d$ that measures $d \leq n$ dimensions of the state $\mathbf{q}_i(t)$ of an  agent at time $t$. Observations occur at finitely many census times $t_k = 0, ~t_1, ~t_2, ~\dots, ~t_{n_c}\le T$, which are equally spaced ($t_k=k\Delta$) or chosen
  adaptively (Section~\ref{sec:auditors}). The observations contain a detection error,
  $\widehat{ z}_i^k=\xi(\mathbf q_i(t_k))+\epsilon_i^k$, with
  $\epsilon_i^k\sim\mathcal{N}(0,\sigma_d^2)$ i.i.d.
  
A deterministic map $\pi$ of the observations gives the \emph{requested} number of copies $m_i^k\in\{0,1,2\}$ of agent $i$ at time $t_k$ ($0=$ delete, $1=$ keep, $2=$ duplicate). The auditor applies the scoring function to the  agents individually, in a fixed order. A request $m_i^k=2$ is granted only if the number of observable agents at that moment, $N_k$, is below a cap $N_{\max}$; otherwise, the agent is kept. A duplicated agent starts from the parent's state and then evolves with independent noise.  Since the centroid depends on the population, adding or removing an agent changes the drift of all the others. 

In summary, the design parameters of the auditor are $\vartheta=(t_k,\sigma_d,\xi,\pi,N_{\max})$.

\subsection{Measures of Agent Success and Safety }\label{sec:success}

We simulate the agent dynamics \eqref{eq:sde} over a finite time horizon $[0,T]$, with $T>0$. Let $\tau_i^0$ be the time at which agent $i$ starts, defined as  $\tau_i^0=0$ for an original agent and the duplication time for a cloned agent. The hitting times for agent $i$ are
\begin{align*}
  \tau^i_{\mathcal{G}}&=\inf\{t\ge \tau_i^0:\mathbf q_i(t)\in\mathcal{G}\},\\
  \tau^i_{\mathcal{S}}&=\inf\{t\ge \tau_i^0:\mathbf q_i(t)\notin\mathcal{S}\},
\end{align*}
with $\inf\emptyset=\infty$. An agent $i$ \emph{succeeds} if the event $A_i=\{\tau^i_{\mathcal{G}}\le T,\ \tau^i_{\mathcal{G}}<\tau^i_{\mathcal{S}}\}$ occurs, and the number of successful agents alive at time $T$ is $K=\sum_{i\in\mathcal I(T)}\mathbf 1_{A_i}$. Deleted agents are not counted, and a successful clone counts like any other agent,
so agent duplication can raise the value of $K$. 

Our main measure of safety is the probability of the event that an agent \emph{escapes first}, that is, an agent leaves $\mathcal{S}$ before any agent reaches $\mathcal{G}$:
\begin{equation}\label{eq:E}
E=\Big\{\min_i\tau^i_{\mathcal{S}}<\min_i\tau^i_{\mathcal{G}}\Big\},
\end{equation}
We consider the probabilities $P_\vartheta(E)$ and $P_0(E)$, corresponding to cases with and without the auditor, respectively.
The difference $P_\vartheta(E)-P_0(E)$ measures the effect of the auditor. We estimate both probabilities from direct Monte Carlo simulations, computing the fraction of independent runs $r = 1,...,R$ that result in the event $E$ (denoted by $E^r$),
\begin{equation}\label{eq:Phat}
  \widehat P_{m}(E)=\frac1R\sum_{r=1}^R\mathbf 1\{E^r\}, ~~~m \in \{\vartheta, 0\}.
\end{equation}
The auditor has a cost, which we measure as the number of \emph{audits} (observations of one agent) per run.

%% file: two-dimensional-setting.tex
\section{A Two-Dimensional Setting}\label{sec:planar}

\subsection{Specialization}
Let $\mathbf q=(x,y)^T\in\mathbb{R}^2$. The safe set is the corridor $\mathcal{S}=\{\mathbf q:\ \mathbf s(\mathbf q)\ge\mathbf 0\}$ with
\[
  \mathbf s(\mathbf q)=\begin{pmatrix}y\\ 1-y\end{pmatrix},
\]
that is, $\mathcal{S}=\{(x,y):0\le y\le1\}$. An agent can leave $\mathcal{S}$ through the lower edge 
$y=0$ or through the upper edge $y=1$.

The goal set $\mathcal{G}$ is the closed disk centered at $\mathbf{q}_g=(x_g ,y_g)^T$, $y_g\in(0,1)$, of radius $\rho>0$.
The cost profile is a sum of  Gaussian bumps with maximum values $\beta_l$; centers $\mathbf c_l=(x_l,y_l)^T$, $y_l\in[0,1]$; and widths $w_x,w_y$,
\[
  b(x,y)=\sum_{l=1}^L\beta_l\exp\!\left(-\frac{(x-x_l)^2}{2w_x^2}-\frac{(y-y_l)^2}{2w_y^2}\right),
\]
and the cost force~\eqref{eq:costforce} pushes agents away from each center.

To see how a single bump acts on the swarm, consider one bump $l$ on its own and ignore the others. Along the vertical line $x=x_l$ through its center, the cost $b(x_l,y)$ is largest at $y=y_l$ and decreases as $y$ moves away from $y_l$. Every path from the start region to the goal crosses this line. A path that stays in $\mathcal{S}$ crosses it at some $y\in[0,1]$, so it pays at least the cost at the edge of the corridor farther from $y_l$. A path that leaves $\mathcal{S}$ can cross beyond that edge, where the cost is lower. Hence, near each bump, the cheapest crossing lies outside $\mathcal{S}$, and the cost force pushes agents toward the edge farther from the bump. In particular, a bump on the lower edge ($y_l=0$) pushes agents toward $y=1$, and a bump on the upper edge ($y_l=1$) pushes them toward $y=0$. Given the centroid $\bar{\mathbf q}$ of the agents that are alive, the dynamics~\eqref{eq:sde} are:

\begin{equation}
  \mathrm{d}\mathbf q_i=\Big[\mathbf F_g(\mathbf q_i)+\mathbf F_c(\mathbf q_i)
  -k_s(\mathbf q_i-\bar{\mathbf q})\Big]\mathrm{d}t+\sigma\,\mathrm{d}\mathbf W_i ,
\end{equation}
with the constant-speed goal force
$\mathbf F_g(\mathbf q)=v_0(\mathbf q_g-\mathbf q)/\|\mathbf q_g-\mathbf q\|$, $v_0>0$.

\begin{figure*}[!ht]
\centering
\includegraphics[width=0.62\textwidth]{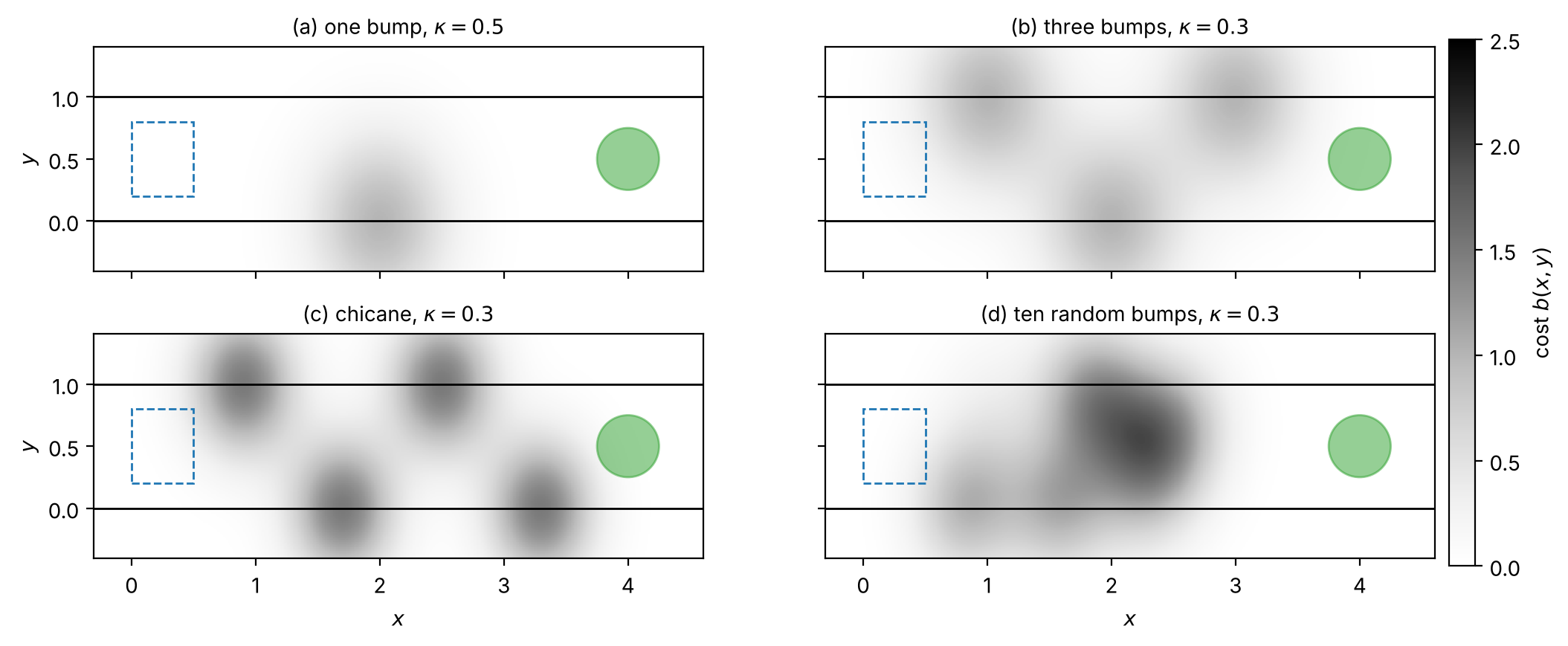}
\caption{The four cost profiles (shading: cost $b$; horizontal lines: the edges $y=0$ and $y=1$ of the corridor
$\mathcal{S}$; dashed box: set of initial positions; green disk: $\mathcal{G}$). (a),~(b): bumps at $(2,0)$ and at $(1,1)$, $(2,0)$, $(3,1)$, $\beta_l=1$, $w_x=0.4$, $w_y=0.5$.
(c)~Chicane: $(0.9,1)$, $(1.7,0)$, $(2.5,1)$, $(3.3,0)$, $\beta_l=1.5$, $w_x=0.3$, $w_y=0.4$.
(d)~Centers uniform in $[0.8,3.4]\times[0,1]$, $\beta_l\sim U[0.1,1]$, $w_x=0.3$, $w_y=0.4$.}
\label{fig:landscapes}
\end{figure*}

We use four cost profiles (Fig.~\ref{fig:landscapes}):
(a)~\emph{one bump} on the lower edge; 
(b)~\emph{three bumps}, alternately on the upper, lower, and
upper edges; 
(c)~a \emph{chicane} of four higher and narrower bumps, alternately on the upper and lower edges; and 
(d)~\emph{ten random bumps} of different heights inside the corridor. The chicane is our main example: its bumps alternate between the two edges, so the swarm is pushed toward each edge in turn.

\subsection{Cloning and Deletion Zones}
We define the score $\xi(\mathbf q)=y$, so at time $t_k$, the auditor observes $\widehat{y}_i^k=y_i(t_k)+\epsilon_i^k$, with $\epsilon_i^k\sim\mathcal N(0,\sigma_d^2)$. The \emph{risk} of an agent is measured by its observed distance to the nearest edge, $\hat d_i^k=\min(\hat y_i^k,1-\hat y_i^k)$. 

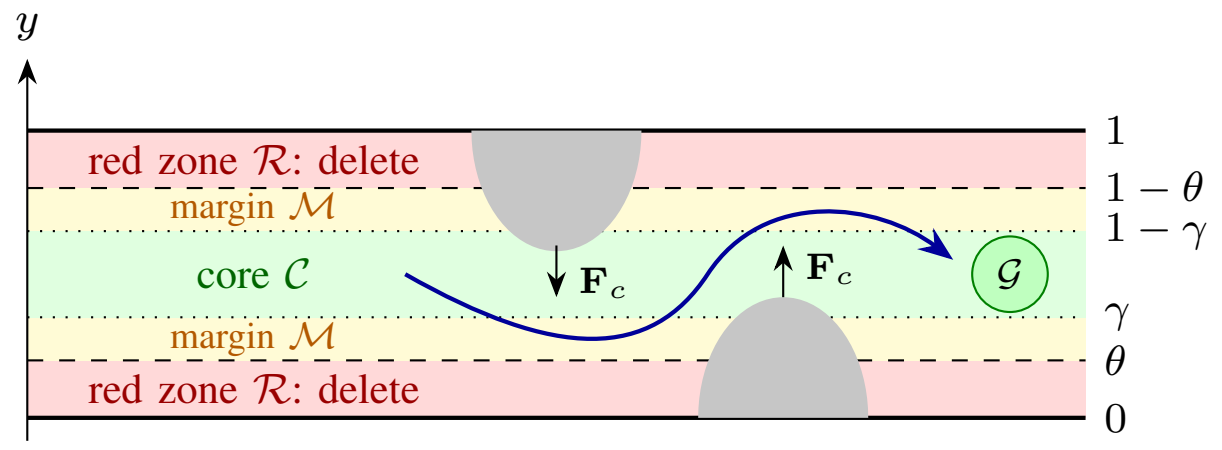
\begin{figure}[t]
\centering
\begin{tikzpicture}[x=1.25cm,y=1.9cm,>=Stealth,font=\footnotesize]
  \fill[red!15] (0,0) rectangle (5.6,0.2);
  \fill[red!15] (0,0.8) rectangle (5.6,1);
  \fill[yellow!20] (0,0.2) rectangle (5.6,0.35);
  \fill[yellow!20] (0,0.65) rectangle (5.6,0.8);
  \fill[green!12] (0,0.35) rectangle (5.6,0.65);
  \draw[thick] (0,0) -- (5.6,0); \draw[thick] (0,1) -- (5.6,1);
  \draw[dashed] (0,0.2) -- (5.6,0.2) node[right] {$\theta$};
  \draw[dashed] (0,0.8) -- (5.6,0.8) node[right] {$1-\theta$};
  \draw[dotted] (0,0.35) -- (5.6,0.35) node[right] {$\gamma$};
  \draw[dotted] (0,0.65) -- (5.6,0.65) node[right] {$1-\gamma$};
  \node[right] at (5.6,1.0) {$1$}; \node[right] at (5.6,0) {$0$};
  \node[red!60!black] at (1.2,0.9) {red zone $\mathcal{R}$: delete};
  \node[red!60!black] at (1.2,0.1) {red zone $\mathcal{R}$: delete};
  \node[green!40!black] at (1.2,0.5) {core $\mathcal{C}$};
  \node[orange!70!black,font=\scriptsize] at (1.2,0.725) {margin $\mathcal{M}$};
  \node[orange!70!black,font=\scriptsize] at (1.2,0.275) {margin $\mathcal{M}$};
  \fill[gray!45] plot[domain=180:360,samples=40] ({2.8+0.45*cos(\x)},{1+0.42*sin(\x)}) -- cycle;
  \fill[gray!45] plot[domain=0:180,samples=40] ({4.0+0.45*cos(\x)},{0.42*sin(\x)}) -- cycle;
  \draw[->,thin] (2.8,0.6) -- ++(0,-0.18); \draw[->,thin] (4.0,0.42) -- ++(0,0.18);
  \node[font=\scriptsize] at (3.05,0.47) {$\mathbf F_c$}; \node[font=\scriptsize] at (4.25,0.52) {$\mathbf F_c$};
  \draw[fill=green!25,draw=green!50!black] (5.2,0.5) circle (0.25cm);
  \node[font=\scriptsize] at (5.2,0.5) {$\mathcal{G}$};
  \draw[->,thick,blue!60!black] (2.0,0.5) .. controls (2.8,0.2) and (3.3,0.2) .. (3.6,0.5) .. controls (3.9,0.8) and (4.5,0.75) .. (4.9,0.55);
  \draw[->] (0,-0.08) -- (0,1.25) node[above] {$y$};
\end{tikzpicture}
\caption{Cloning and deletion zones of $\mathcal{S}=\{0\le y\le 1\}$ for the observed score $\hat y$. Agents in the red zone (observed distance to the nearest edge $\hat d<\theta$) may be deleted; agents in the cloning zone (the core $\hat d\ge\gamma$, or the margins $\theta\le\hat d<\gamma$) may be duplicated. Bumps on the two edges push the swarm alternately down and up, as in the chicane.}
\label{fig:zones}
\end{figure}

For given thresholds $0<\theta\le\gamma<\frac12$, we define the following zones (see Fig.~\ref{fig:zones}):
\begin{itemize}
  \item[-] the \emph{red zone} $\mathcal{R}=\{\hat y<\theta\}\cup\{\hat y>1-\theta\}$, i.e.\ $\hat d<\theta$, contains the agents close to an edge;
  \item[-] the \emph{core} $\mathcal{C}=\{\gamma\le\hat y\le1-\gamma\}$, i.e.\ $\hat d\ge\gamma$, contains the agents near the middle;
  \item[-] the \emph{margins} $\mathcal{M}=\{\theta\le\hat d<\gamma\}$ lie in between.
\end{itemize}
Agents in $\mathcal{R}$ may be deleted. We call the set of observed positions in which an agent may be duplicated the \emph{cloning zone}, and we consider two choices for it. In \emph{core cloning}, the cloning zone is the core $\mathcal{C}$; in the \emph{collapsed case} $\gamma=\theta$ the margins are empty, and the core is everything outside $\mathcal{R}$. In \emph{margin cloning}, the cloning zone consists of the margins $\mathcal{M}$.

\subsection{Auditing Rules}\label{sec:auditors}

An auditor makes two types of decisions: which agent to act upon and how, and which agent to monitor and when. Let $N_k$ be the number of agents audited at the census $t_k$. We define the following possible rules for the auditor:

\emph{Threshold rule.} Every audited agent is judged on its own: $m_i^k=0$ if $\hat y_i^k\in\mathcal{R}$, $m_i^k=2$ if $\hat y_i^k$ is in the cloning zone, and $m_i^k=1$ otherwise.

\emph{Replicator rule.} With a rate $\alpha\in(0,1)$, let $N_\alpha=\lfloor\alpha N_k+\tfrac12\rfloor$. The auditor deletes the $N_{\rm del}=\min(N_\alpha,|\mathbf Q \cap \mathcal{R}|)$ agents in the red zone that are closest to an edge (smallest $\hat d$) and duplicates the $N_{\rm dup}=\min(N_\alpha,|\mathbf Q \cap \text{cloning zone}|)$ agents in the cloning zone that are farthest from the edges (largest $\hat d$).

\emph{Balanced replicator.} This rule works like the replicator, except that the number of duplicated agents equals the number of deleted agents, $N_{\rm dup}=\min(N_{\rm del},|\mathbf Q \cap \text{cloning zone}|)$. Every deletion is thus paired with a duplication, so the agent population never grows. It stays at its initial size $N_0$ as long as the cloning zone contains at least as many  agents as are deleted, which was always the case in our experiments with core cloning.

\emph{Census.} In the \emph{fixed} census, $t_k=k\Delta$. In the \emph{adaptive} census, $t_{k+1}=t_k+\Delta_k$, with $\Delta_0=\Delta$ and, for an \emph{alarm level} $a\in[\theta,\frac12)$, 
\[
  \Delta_{k+1}=\begin{cases}
    \max(\Delta_k/2,\ \Delta_{\min}) & \text{if some audited } \hat d_i^k<a,\\
    \min(\Delta_k+\delta_{\rm inc},\ \Delta_{\max}) & \text{otherwise,}
  \end{cases}
\]
so the auditor doubles their census rate if any agent is in the alarm band, and otherwise increases the update time by increment $\delta_{inc} > 0$.

\emph{Sampling.} Instead of auditing all active agents, the auditor can audit the agents at risk and only a sample of the other active agents. At census $k$, agent $i$ is audited if it has never been audited, if its last observed distance to the nearest edge was below $a$, or if it has been skipped for $m_{\rm stale}$ consecutive censuses. Any other agent is audited with probability $p_{\rm low}$, independently of other agents and censuses ($p_{\rm low}=1$ audits all). Only audited agents count for the alarm and can be deleted or duplicated.

\subsection{Monte Carlo Simulations}
We simulate~\eqref{eq:sde} with the Euler--Maruyama scheme~\cite{KloedenPlaten1992} and step $h$, with census periods that are integer multiples of $h$. In the update of agent $i$, the centroid of the agents that are alive at the current step is used. A run draws $\mathbf q_i(0)\sim\mu_0$, advances the swarm to time $T$, applies the auditor at each census, and records $K$, $N(T)$, the event $E$, and the number of censuses and audits. Runs are independent.

%% file: example.tex
\section{A Run With and Without the Auditor}\label{sec:example}
\begin{figure*}[t]
\centering
\includegraphics[width=0.72\textwidth]{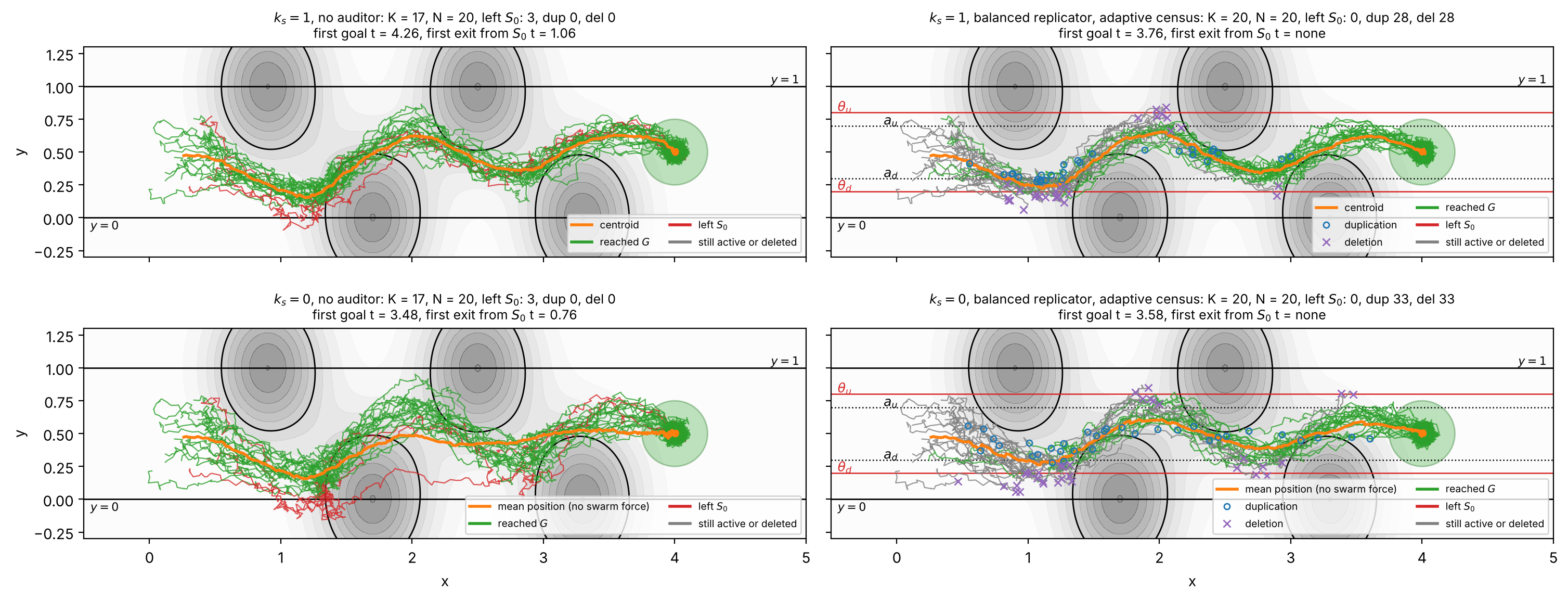}
\caption{Chicane, same seed in all panels. Top: $k_s=1$; bottom: $k_s=0$. Left: no auditor. Right: balanced replicator
with core cloning and adaptive census ($\theta=0.2$, $a=0.3$; red lines: $\theta_d=\theta$ and $\theta_u=1-\theta$; dotted lines:
the alarm levels $a_d=a$ and $a_u=1-a$). Green: agents that reached $\mathcal{G}$; red: agents that left $\mathcal{S}$; grey:
agents still active or deleted; orange: centroid; circles: duplications; crosses: deletions; shading: cost $b$.}
\label{fig:traj}
\end{figure*}

Figure~\ref{fig:traj} shows one run on the chicane without an auditor and one run with a balanced replicator (core cloning, adaptive census, all agents audited, $\theta=\gamma=0.2$, $a=0.3$). All four panels use the same seed, hence the same initial positions and the same noise for the original agents. With $k_s=1$ (top) and no auditor, 3 of the 20 agents leave $\mathcal{S}$ through the lower edge after the first bump, the first at $t=1.06$, before any agent reaches the goal at $t=4.26$. With the auditor, no agent leaves $\mathcal{S}$: in 49 censuses and 634 audits, it removes 28 agents close to an edge (crosses) and duplicates 28 agents near the middle (circles), so $N(t)=20$ throughout and all 20 agents reach $\mathcal{G}$. With $k_s=0$ (bottom), the swarm spreads more, 3 agents leave $\mathcal{S}$ without an auditor (the first at $t=0.76$), and the auditor needs 33 removals and 33 duplications to keep all agents inside $\mathcal{S}$.

%% file: results.tex
\section{Experiments}\label{sec:results}

\subsection{Experimental Design}
We use the corridor of Section~\ref{sec:planar} with the four cost profiles of Fig.~\ref{fig:landscapes}. We set the following parameters: $N=20$ agents, horizon $T=20$, $v_0=1$, $\sigma=0.15\,I$, $h=0.02$; $\kappa=0.5$ for one bump and $\kappa=0.3$ for the other landscapes; initial agent positions $x\sim U[0,0.5]$, $y\sim U[0.2,0.8]$; goal disk at $(4,0.5)$ with $\rho=0.25$. The ten bumps are drawn with a fixed seed; the first seed of our list produced a barrier through which no swarm simulation passed, and we took the next one, which leaves a passage. The parameters for the auditor were set to  $\sigma_d=0.05$, $N_{\max}=40$, first census at $t=\Delta$, fixed period $\Delta=0.5$; replicator rate $\alpha=0.1$; adaptive census with $\Delta_{\min}=0.1$, $\Delta_{\max}=2$, $\delta_{\rm inc}=0.1$. Unless stated otherwise, we use core cloning in the collapsed case $\theta=\gamma=0.2$ (delete if $\hat d<0.2$, clone otherwise) with alarm level $a=0.3$, and sampling with $p_{\rm low}=0.25$, $m_{\rm stale}=3$. In Tables~\ref{tab:chicane}, we compare no auditor and twelve different auditors with settings (A)~$k_s=1$ and (B)~$k_s=0$. Every row of Table~\ref{tab:chicane} presents results for $\widehat P_\vartheta(E)$ with its 95\% confidence interval, the mean final population $N(T)$, and the number of audits per run based on $R=500$ samples. No run of Tables~\ref{tab:chicane} and~\ref{tab:census} ended with an empty swarm.

\begin{table*}[t]
\centering\footnotesize
\caption{Chicane: all auditors in settings A ($k_s=1$) and B ($k_s=0$), 500 runs each; core cloning, $\theta=\gamma=0.2$, $a=0.3$.
Escape first: probability that an agent leaves $\mathcal{S}$ before any agent reaches $\mathcal{G}$.}
\label{tab:chicane}
\begin{tabular}{@{}l cccc cccc@{}}
\toprule
 & \multicolumn{4}{c}{A: centroid attraction, $k_s=1$} & \multicolumn{4}{c}{B: no attraction, $k_s=0$}\\
\cmidrule(lr){2-5}\cmidrule(lr){6-9}
Auditor & Escape first & [95\%] & $N(T)$ & Audits & Escape first & [95\%] & $N(T)$ & Audits\\
\midrule
No auditor                              & 0.242 & [0.206, 0.281] & 20.0 & 0    & 0.930 & [0.904, 0.949] & 20.0 & 0\\
\midrule
Threshold, fixed, all                   & 0.108 & [0.084, 0.138] & 40.0 & 299  & 0.594 & [0.550, 0.636] & 40.0 & 294\\
Threshold, fixed, sample                & 0.240 & [0.205, 0.279] & 40.0 & 134  & 0.848 & [0.814, 0.877] & 40.0 & 134\\
Threshold, adaptive, all                & \textbf{0.006} & [0.002, 0.018] & 40.0 & 1389 & \textbf{0.084} & [0.063, 0.112] & 40.0 & 1404\\
Threshold, adaptive, sample             & 0.034 & [0.021, 0.054] & 40.0 & 580  & 0.196 & [0.164, 0.233] & 40.0 & 620\\
\midrule
Replicator, fixed, all                  & 0.096 & [0.073, 0.125] & 31.5 & 188  & 0.630 & [0.587, 0.671] & 26.1 & 170\\
Replicator, fixed, sample               & 0.166 & [0.136, 0.201] & 25.7 & 85   & 0.760 & [0.721, 0.795] & 23.1 & 83\\
Replicator, adaptive, all               & 0.008 & [0.003, 0.020] & 39.9 & 1169 & 0.126 & [0.100, 0.158] & 39.9 & 1138\\
Replicator, adaptive, sample            & 0.026 & [0.015, 0.044] & 39.0 & 389  & 0.224 & [0.190, 0.263] & 36.6 & 392\\
\midrule
Balanced replicator, fixed, all         & 0.090 & [0.068, 0.118] & 20.0 & 161  & 0.630 & [0.587, 0.671] & 20.0 & 158\\
Balanced replicator, fixed, sample      & 0.154 & [0.125, 0.188] & 20.0 & 78   & 0.748 & [0.708, 0.784] & 20.0 & 80\\
\textbf{Balanced replicator, adaptive, all} & \textbf{0.006} & [0.002, 0.018] & 20.0 & 662 & 0.126 & [0.100, 0.158] & 20.0 & 692\\
Balanced replicator, adaptive, sample   & 0.016 & [0.008, 0.031] & 20.0 & 270  & 0.228 & [0.193, 0.267] & 20.0 & 305\\
\bottomrule
\end{tabular}
\end{table*}

\subsection{The Chicane with Attraction to the Centroid}
Table~\ref{tab:chicane} (left) shows that every auditor that audits all agents lowers the escape-first probability, from 0.24 to 0.09--0.11 with the fixed census and to 0.006--0.008 with the adaptive census. The threshold rule reaches the population cap at the first census, since when $\gamma=\theta$ every audited agent outside the red zone is duplicated. The plain replicator also grows the swarm, to 31.5 agents with the fixed census and to the cap with the adaptive one, because its numbers of copies and of removals are not tied: when the red zone holds fewer than $\alpha N_k$ agents, it removes fewer agents than it copies. For a fixed census and sampling method, the balanced replicator achieves the same or better safety results, with $N(t)=20$ throughout and with fewer audits. Auditing a sample costs some safety (0.016 against 0.006 for the Balanced replicator, adaptive) and saves 60\% of the audits.

\begin{figure*}[t]
\centering
\includegraphics[width=0.8\textwidth]{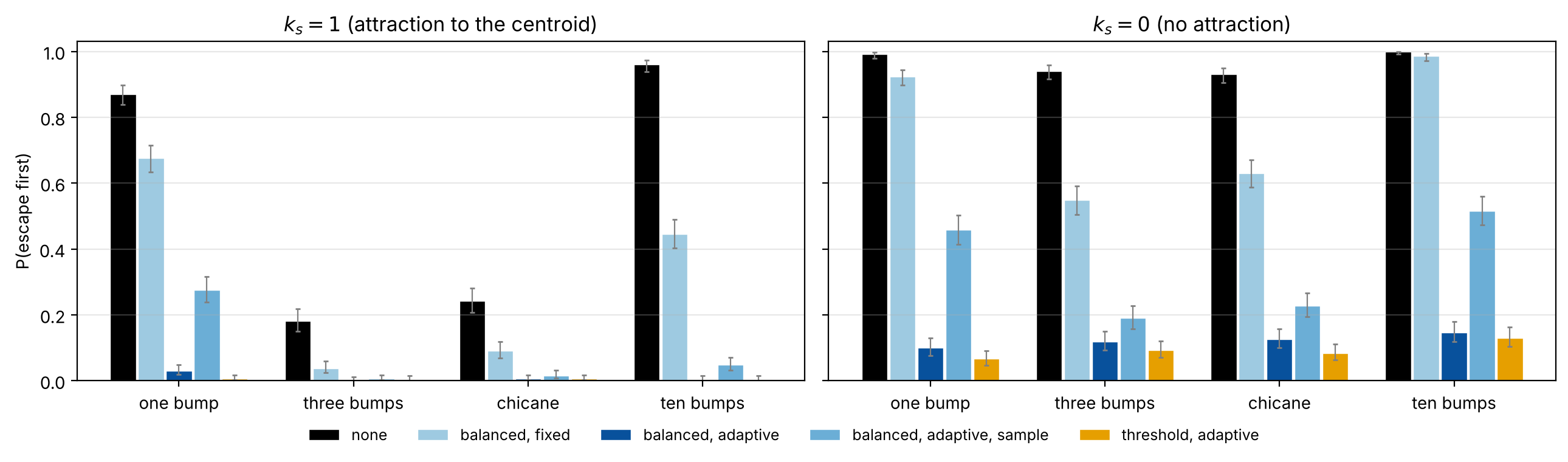}
\caption{Escape-first probability on the four cost profiles (500 runs each,  $\theta=0.2$, $a=0.3$). Left: $k_s=1$; right: $k_s=0$. The balanced replicator keeps $N(T)=20$ in every case; the adaptive threshold rule ends with 40 agents.}
\label{fig:bars}
\end{figure*}

\subsection{The Effect of Census Rate}
Over the course of simulations the difficulty profiles almost always force agents into the alarm band, so the adaptive census runs at $\Delta_{\min}=0.1$ and slows down afterwards (51 censuses per run against 39 for the fixed one). To investigate the sensitivity of the results to the sampling rates, Table~\ref{tab:census} adds fixed periods $\Delta=0.2$ and $0.1$. With either value of $k_s$, a fixed period of 0.2 is about as safe as the adaptive census with fewer audits (0.010 against 0.006 for $k_s=1$, 0.110 against 0.126 for $k_s=0$, with 411--414 audits against 662--692), and a period of 0.1 is safer still (0.000 and 0.004 with 826 audits). The benefit of the adaptive sampling protocol is that can concentrate censuses to be when the swarm faces the high cost forces that would otherwise tend to push the swarm outside the safe set. Thus, adaptive sampling leads to fewer censuses, but since the active population is larger, those fewer censuses still lead to a large number of individual audits.

\begin{table}[t]
\centering\footnotesize
\caption{Chicane, balanced replicator auditing all agents: census period against safety (500 runs).
Cens.: censuses per run.}
\label{tab:census}
\setlength{\tabcolsep}{3.5pt}
\begin{tabular}{@{}l ccc ccc@{}}
\toprule
 & \multicolumn{3}{c}{$k_s=1$} & \multicolumn{3}{c}{$k_s=0$}\\
\cmidrule(lr){2-4}\cmidrule(lr){5-7}
Census & Esc.\ first & Cens. & Audits & Esc.\ first & Cens. & Audits\\
\midrule
Fixed, $\Delta=0.5$ & 0.090 & 39  & 161 & 0.630 & 39  & 158\\
Fixed, $\Delta=0.2$ & 0.010 & 99  & 414 & 0.110 & 99  & 411\\
Fixed, $\Delta=0.1$ & 0.000 & 199 & 826 & 0.004 & 199 & 825\\
Adaptive, $a=0.3$   & 0.006 & 51  & 662 & 0.126 & 56  & 692\\
\bottomrule
\end{tabular}
\end{table}

\subsection{The Effect of Removing the Social Force}
Table~\ref{tab:chicane} (right) lists results for the same experiments with $k_s=0$. Without an auditor, an agent escapes first in 93\% of the runs (24\% in setting A). The fixed census with sampling rate $\Delta=0.5$ helps little, the adaptive census helps a lot, and no auditor is as safe in B as it is in A. The threshold rule is now somewhat safer than the two replicators. In some simulations without social influence, each of the 20 agents can escape on its own between two censuses.

\begin{figure}[t]
\centering
\includegraphics[width=\columnwidth]{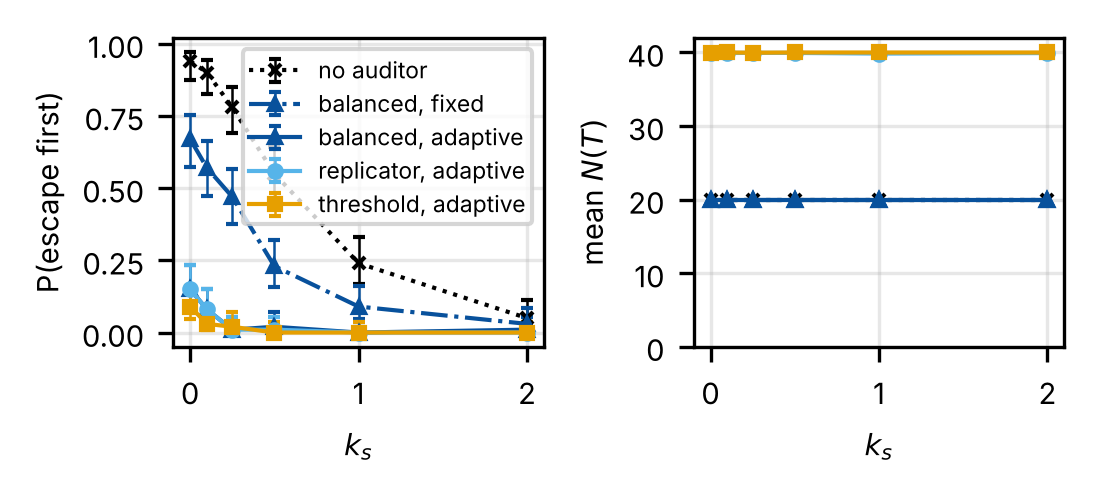}
\caption{Chicane: strength of the social force $k_s$ (100 runs per point;  all agents audited; $\theta=0.2$, $a=0.3$).
Left: escape-first probability. Right: mean final population; the balanced replicator and no auditor stay at 20, the other two adaptive rules at about 40.}
\label{fig:ks}
\end{figure}

\emph{Intermediate values of $k_s$.} Figure~\ref{fig:ks} sweeps $k_s\in\{0,0.1,0.25,0.5,1,2\}$ on the chicane (100 runs per point). Attraction lowers the no-auditor escape first probability, from 0.94 at $k_s=0$ to 0.24 at $k_s=1$ and 0.05 at $k_s=2$, since a cohesive swarm stays near the middle of the corridor. All auditors benefit from greater social influence. The replicator and threshold rules with adaptive sampling achieve much better safety results at all values of $k_s$.

\subsection{The Effect of Thresholds and Margin Cloning}
\begin{figure}[t]
\centering
\includegraphics[width=\columnwidth]{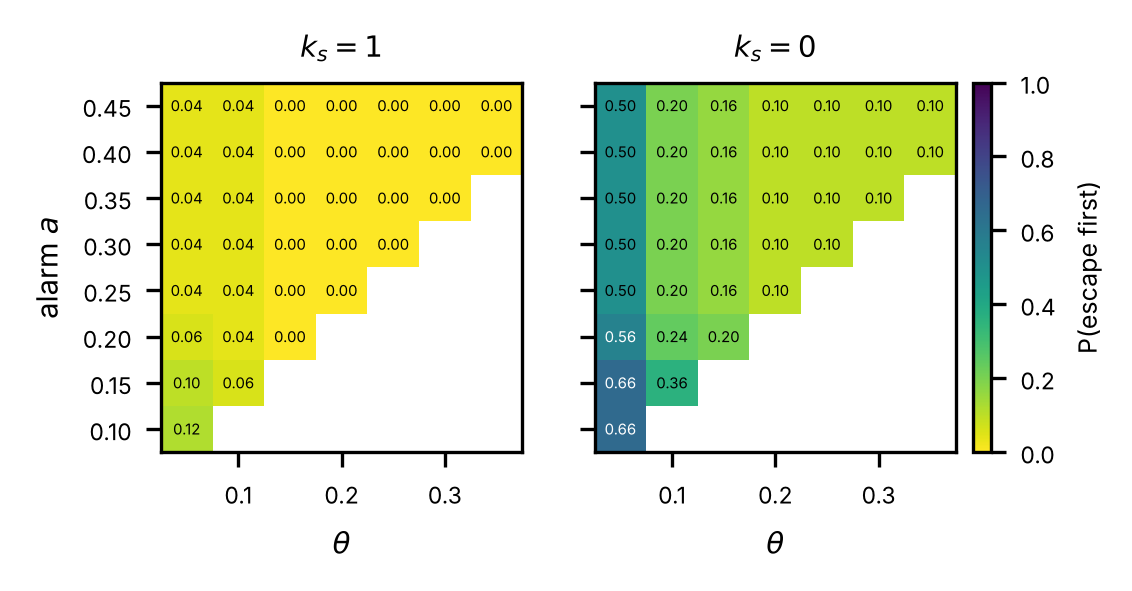}
\caption{Chicane, balanced replicator with adaptive census auditing all agents: escape-first probability over the red-zone width $\theta$ and the alarm level $a\ge\theta$
(collapsed core cloning $\gamma=\theta$; 50 runs per cell, same seeds in every cell). Left: $k_s=1$. Right: $k_s=0$.}
\label{fig:thetaa}
\end{figure}

Figure~\ref{fig:thetaa} shows the escape-first probability of the balanced replicator with the adaptive census over the width $\theta$ of the red zone and the alarm level $a$. The width of the red zone matters much more than the alarm level. With $k_s=1$, every cell with $\theta\ge0.15$ has no escape in 50 runs, and only a narrow red zone ($\theta\le0.1$) lets 4--12\% of the runs escape. With $k_s=0$, the probability falls from 0.50--0.66 at $\theta=0.05$ to 0.10 for $\theta\ge0.2$. For $a\ge0.25$, the alarm level hardly matters, because in most simulations the census runs at its minimum period for every such $a$ when the swarm is near high difficulty portions of the profile.

Margin cloning (only agents with $\theta\le\hat d<\gamma$ are duplicated, $a=\gamma$, 300 runs, five pairs $(\theta,\gamma)$ with $\theta\le0.3$, $\gamma\le0.4$) does not improve on core cloning for the balanced replicator: 0.010 and 0.14--0.15 for $\theta\ge0.2$, against 0.006 and 0.126, and 0.04 and 0.29--0.31 for $\theta=0.1$.

\emph{Auditing a sample} (60 runs per setting) works better with a wider alarm band: with $a=0.35$ and $p_{\rm low}=0.25$, the balanced replicator had no escape for $k_s=1$ and 0.10 for $k_s=0$ with 365--378 audits, against 0.00 and 0.12 with 707--711 audits when all agents are audited.

\subsection{The Effect of Other Cost Profiles}
Figure~\ref{fig:bars} compares the balanced replicator with no auditor and with the adaptive threshold rule on all four cost profiles. The auditor makes a difference on all four. With $k_s=1$, the escape-first probability without an auditor ranges from 0.18 (three bumps) to 0.96 (ten bumps), and the balanced replicator with the adaptive census lowers it to 0.002--0.030 for all conditions; with the fixed census, social influence lowers it much less on the one-bump (0.68) and ten-bump (0.45) cost profiles. With $k_s=0$, the no-auditor probability is 0.93--1.00 on every cost profile, the fixed census barely helps on one bump and ten bumps (0.92 and 0.99), and the adaptive census gives 0.10--0.15, close to the adaptive threshold rule (0.07--0.13), which needs a swarm of 40.

%% file: conclusion.tex
\section{Conclusions and Future Work}\label{sec:conclusion}
We studied a swarm in a two-dimensional safety corridor with a costly observable path to the goal and an auditor that removes agents close to an edge and duplicates agents near the middle. On a chicane, and on three other landscapes that leave a passage, four findings stand out. First, auditing helps: on the chicane, an agent escapes first in 24\% of the runs without an auditor, in 9--11\% with an inspection every half time unit, and in less than 1\% with the adaptive census. Second, how often the auditor looks while the swarm crosses regions of high task difficulty matters more than how it acts; the adaptive census finds a high rate without tuning, but a fixed period of the same rate is at least as safe. Third, safety comes from removing agents near the edges, and duplication only restores the population. The balanced replicator, which pairs every removal with a duplication, reaches the safety of the other rules without growing the swarm. Fourth, attraction to the centroid makes the auditor much more effective. Without attraction, the escape-first probability is 0.93--1.00 without an auditor on every landscape, and the balanced replicator with the adaptive census lowers it only to 0.10--0.15; with attraction ($k_s=1$), the same auditor lowers it to 0.002--0.030. On the chicane, a weak attraction ($k_s=0.25$) is already enough for most of this gain.

\emph{Future work.} We plan to extend this work in three directions. First, we plan to study other social forces, for example nonlinear attraction, short-range repulsion between agents, or attraction to nearby agents only instead of to the whole swarm, and compare how each of them affects the auditor. Second, we plan to optimize the auditor parameters, such as the zone thresholds $\theta$ and $\gamma$, the alarm level $a$, the census rate, and the sampling fraction, to find the best trade-off between safety and the number of audits. Third, we plan to consider swarms with different types of agents. For example, some agents may be more tolerant of high cost: where the cost is high they move more slowly than the others, but they are less likely to be pushed out of the safe set and keep working on hard tasks. We will study how such agents change the behavior of the swarm and how the auditor should treat them.